\documentclass[letterpaper,10pt,conference]{ieeeconf}
\IEEEoverridecommandlockouts
\usepackage[T1]{fontenc}
\usepackage{amsmath,amssymb}
\usepackage{graphicx}
\usepackage[caption=false,font=footnotesize]{subfig}
\usepackage{booktabs,array,tabularx}
\usepackage{xcolor}
\usepackage{cite}
\usepackage{tikz}
\usetikzlibrary{arrows.meta,positioning,fit,calc,backgrounds,shapes.geometric,plotmarks}
\usepackage[hidelinks]{hyperref}
\newcommand{\method}{ADLIB}
\newcommand{\dm}{DM}
\newcommand{\ntasks}{15}
\newcommand{\nmotions}{74}

\newcommand{\gA}{\textsc{Track}}
\newcommand{\gB}{\textsc{Plan}}
\newcommand{\gC}{\textsc{Fast}}

\definecolor{agentc}{RGB}{118,92,190}
\definecolor{jevc}{RGB}{18,128,116}
\definecolor{robotc}{RGB}{204,120,20}
\definecolor{inkc}{RGB}{40,44,52}
\definecolor{softc}{RGB}{244,245,247}
\definecolor{alertc}{RGB}{196,62,52}

\newif\ifanonymous
\anonymousfalse

\newcommand{\website}{\href{https://dnjsxor999.github.io/Agentic-Motion-Adaptation/}{\textcolor{blue}{project website}}}
\ifanonymous
  \newcommand{\videonote}{Videos are provided in the supplementary material.}
\else
  \newcommand{\videonote}{Videos are available on the \website.}
\fi

\newif\ifappendix \appendixtrue
\newcommand{\app}[1]{\ifappendix Appendix~\ref{#1}\else the online appendix\fi}

\newcolumntype{Y}{>{\raggedright\arraybackslash}X}
\title{\LARGE\bf \method: Agentic Motion Adaptation on Demand\\
for Humanoid Loco-Manipulation with Improvised Behaviors}
\ifanonymous
  \author{Anonymous Authors}
\else
  \author{Wontaek Kim$^{1,*}$, Daesol Cho$^{1}$, Jeongeun Park$^{1}$, Minjung Kim$^{1}$, Chan Lee$^{2}$, Jennifer G. Kim$^{1,\dagger}$, Sehoon Ha$^{1,\dagger}$%
  \thanks{$^{1}$Georgia Institute of Technology, Atlanta, GA, USA.}%
  \thanks{$^{2}$Neuromeka Co., Ltd.}%
  \thanks{$^{*}$Project lead. $^{\dagger}$Corresponding authors.}}
\fi

\begin{document}
\maketitle
\thispagestyle{empty}
\pagestyle{empty}
\makeatletter\global\@topnum\z@\makeatother
\begin{figure}[t]
\centering
\vspace*{5pt}%
\includegraphics[width=\linewidth]{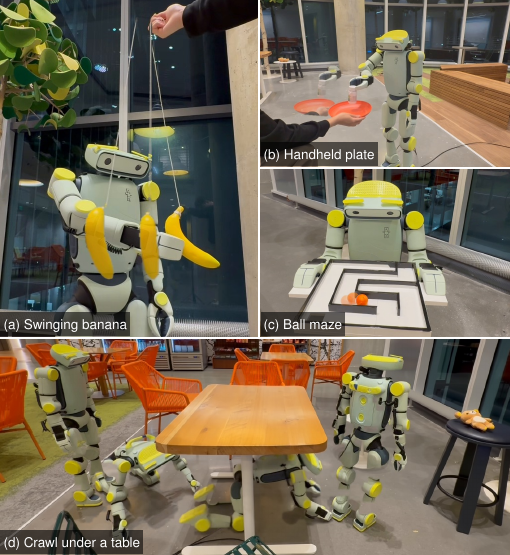}
\caption{\method\ on a real humanoid, with onboard RGB-D perception only and no task-specific training. (a)~It snatches a banana off a swinging string. (b)~It sets a bottle down on a plate that a person holds out. (c)~It steers a ball through a maze held in both hands. (d)~It crawls under a table to fetch a toy. Four instants of one run are overlaid.}
\label{fig:teaser}
\vspace{-12pt}
\end{figure}

\begin{abstract}

A humanoid working among people must adjust its motion as the scene changes and reconsider what to do only when adjustment fails. Language models reason slowly, so agentic robot policies either follow a program written in advance or consult the model at every step. Neither decides \emph{when to reason}: whether a change requires a new decision or only an adjustment of the running motion. We present \method, a humanoid loco-manipulation system with \emph{on-demand reasoning}. A language agent (LA) decides \emph{what} by choosing a motion from a library. A fast decision model (\dm), a non-generative vision-language model, decides \emph{how} and \emph{when}: it edits the motion to fit the scene, silently re-edits it as the scene changes, and asks the LA to rethink only when no fit remains. \method\ needs only onboard RGB-D perception and no task-specific training. On \ntasks\ simulated tasks with moving targets, multi-step strategies, and fast dynamics, \method\ succeeds in 80.7\% of the episodes, whereas two recent agentic policies reach at most 36.7\%. Ablations show that silent re-editing accounts for most of this advantage and that rethinking is still required when no edit suffices. On a real humanoid, \method\ snatches a banana off a swinging string, crawls under a table to fetch a toy, and sets a bottle on a plate that a person holds out. \videonote
\end{abstract}

\section{Introduction}
\label{sec:intro}
People have a natural ability to improvise their behavior as the world changes around them. They adjust most of their movements without deliberation, and stop to think only when adjustment fails. A hand reaching for a cup follows the cup when someone nudges it, and a person in a crowd steps around others without planning each step. The person pauses to decide what to do instead only in more complex cases, such as a cup moved out of reach or a blocked path. A humanoid working among people needs the same abilities: a fast adjustment of the motion under way, a slower decision about what to do, and a way to determine which of the two a change requires.

Recent advances in language models have given robots the slower decision about what to do in a zero-shot manner. In agentic robotics, a robot takes on a new task from a few sentences of instruction without task-specific training. Two paradigms have emerged, which differ in when the model is consulted. In the \emph{program-writing} paradigm, the model writes the policy as a program before execution~\cite{liang2023cap,singh2023progprompt,fu2026capx,lu2026aspire,acecap2026,choi2026hugo}. The program then reacts at control rate, but only to the changes it was written for. In the \emph{agent-in-the-loop} paradigm, the model stays in the loop as an agent that observes, calls tools, and issues motion commands step by step~\cite{jia2026agp,chen2026amp,gao2026hexashell,yao2026ebench}. Such an agent can reconsider anything, but each decision costs seconds of inference~\cite{jia2026agp,acecap2026,li2026racap}, and a moving target is gone by the time the decision arrives. Dual-system vision-language-action models add a fast policy~\cite{shi2025hirobot,nvidia2025groot,wang2026dash}, and a learned predictor can decide when to call the language model~\cite{liu2026rarrl}, but both require training. Without such training, none of these systems has a fast layer that adjusts the motion and decides \emph{when to reason}, that is, whether a change requires a new decision or only an adjustment of the running motion.

Deciding when to reason is difficult for three reasons. First, the change itself does not reveal whether an adjustment is enough or a new decision is needed. A cup that is nudged a few centimeters and a cup that is pushed behind an obstacle both simply move. Whether the hand can still reach the cup depends on where the robot stands and what lies in the way, not on how far the cup has moved. No simple rule, such as a distance threshold, can therefore distinguish the two. Second, the robot must make this distinction several times a second while it moves, using only what its own camera sees, so it cannot ask the language model, whose answer would itself take seconds. Third, on a humanoid the distinction involves the whole body, because an adjustment is enough only if the adjusted motion also keeps the body balanced and coordinated.

In this paper, we assign the decision of when to reason to a fast decision model (\dm), which carries out each motion that the language agent (LA) chooses. The \dm\ is non-generative: its vision-language model~\cite{openai2026decisions} returns a probability for each of a few given options instead of generating text, which allows it to look at the scene several times a second. At every look, it fits the motion to the scene, so it knows as a by-product whether the motion can still be fitted, which the change itself does not reveal. As long as a fit exists, the \dm\ re-edits the running motion in place without calling the LA (a \emph{silent re-edit}). When no fit remains, the \dm\ halts the motion and asks the LA to \emph{rethink} what to do instead, such as using the other hand, stepping aside, or crawling. We call this principle \emph{on-demand reasoning}.

\method\ realizes on-demand reasoning with a library of editable motions. The LA decides \emph{what} to do: it chooses a motion from the library, such as a reach or a crawl, and binds it to an object or region that the robot perceives. Each motion is stored with an explicit set of options for how it may be performed, such as the side from which the hand approaches. The \dm\ decides \emph{how}: it selects the option that suits the scene and edits the motion's control points accordingly. Because the options are explicit, a fit exists exactly when a suitable option remains, and this test determines \emph{when} the LA is needed. On a humanoid, the edited motion also keeps the whole-body coordination of the original movement and runs on the robot's existing controllers, which keep the body balanced, so \method\ needs no task-specific training.

In simulation and on a real humanoid, \method\ completes tasks in changing scenes on which existing agentic policies largely fail. On \ntasks\ simulated loco-manipulation tasks with moving targets, multi-step strategies, and fast dynamics, \method\ succeeds in 80.7\% of 150 episodes. In contrast, recent policies from the two paradigms, program-writing~\cite{choi2026hugo} and agent-in-the-loop~\cite{jia2026agp}, reach at most 36.7\%, even after practice episodes that \method\ does not use. Ablations show that silent re-editing accounts for most of this advantage, and that rethinking is still required when no edit can complete a step. On a real Sprout humanoid~\cite{fauna2026sprout} with only onboard RGB-D perception, the same system snatches a banana off a swinging string and crawls under a table to fetch a toy (Fig.~\ref{fig:teaser}). Our contributions are:
\begin{itemize}
\item \textbf{\method}, a humanoid loco-manipulation system with \emph{on-demand reasoning}: a language agent (LA) decides \emph{what} to do, and a fast decision model (DM) decides \emph{how} to do it and \emph{when} to reason (Sec.~\ref{sec:method}).
\item \textbf{A task suite and analysis for changing scenes}: \ntasks\ simulated tasks with environment-side success judges, a comparison with policies from both paradigms, and an analysis of what silent re-editing and rethinking each contribute (Secs.~\ref{sec:exp} and~\ref{sec:eval}).
\item \textbf{Real-robot validation} in five scenes on a Sprout humanoid (Sec.~\ref{sec:real}).
\end{itemize}

\section{Related Work}
\label{sec:related}
\noindent\textbf{Language agents as robot policies.}
Early systems used language models to sequence learned skills~\cite{ichter2023saycan,huang2023innermonologue} or to write programs and spatial objectives over perception and control primitives~\cite{liang2023cap,singh2023progprompt,huang2023voxposer,huang2025rekep}. The program-writing line has since grown into coding agents that develop, test, and accumulate robot code over many trials~\cite{fu2026capx,lu2026aspire,wang2026sear,acecap2026,chen2026controlled}, while a second line lets a general-purpose agent drive the robot through tool calls~\cite{jia2026agp,chen2026amp,gao2026hexashell,yao2026ebench}. On humanoids, HuGo writes and refines closed-loop policy code over a frozen whole-body controller~\cite{choi2026hugo}, KINO passes keyframes chosen by a vision-language model to a learned tracker~\cite{chen2026kino}, and MOTIO engineers skills from videos and motion references~\cite{spatialtemporalai2026motio}. Because run-time inference is slow~\cite{acecap2026,li2026racap}, these systems usually move reasoning out of execution, into code and skills refined offline over repeated trials. \method\ keeps the LA online, commanding motions instead of code, and calls it only when a motion no longer fits. A new task therefore needs no trials for refinement, and most changes in the scene are answered without waiting for the LA.

\begingroup\setlength{\parskip}{0pt plus 12pt minus 0.1ex}
\noindent\textbf{Monitoring, replanning, and when to reason.}
Language planners receive execution outcomes as feedback~\cite{huang2023innermonologue}, and dedicated monitors detect and explain failed steps~\cite{liu2023reflect,guo2024doremi,duan2024aha,zhou2025cam}, but their remedy is a new plan from the language model. Dual-system vision-language-action models pair a slow reasoning model with a fast action model~\cite{shi2025hirobot,nvidia2025groot,wang2026dash}, and asynchronous schemes query the slow model again on a fixed schedule or an event trigger~\cite{black2025rtc,wu2026react}. RARRL learns when an embodied agent should invoke language-model reasoning~\cite{liu2026rarrl}, so the fast policy and the decision to call the slow model both require training. The \dm\ needs no such training, because it judges a running motion by whether the motion still fits the scene and resolves most changes by editing the motion. The LA is therefore called only for changes that no edit can absorb, and all others are handled within a fraction of a second.

\begin{figure*}[t]
  \centering
  \includegraphics[width=\textwidth]{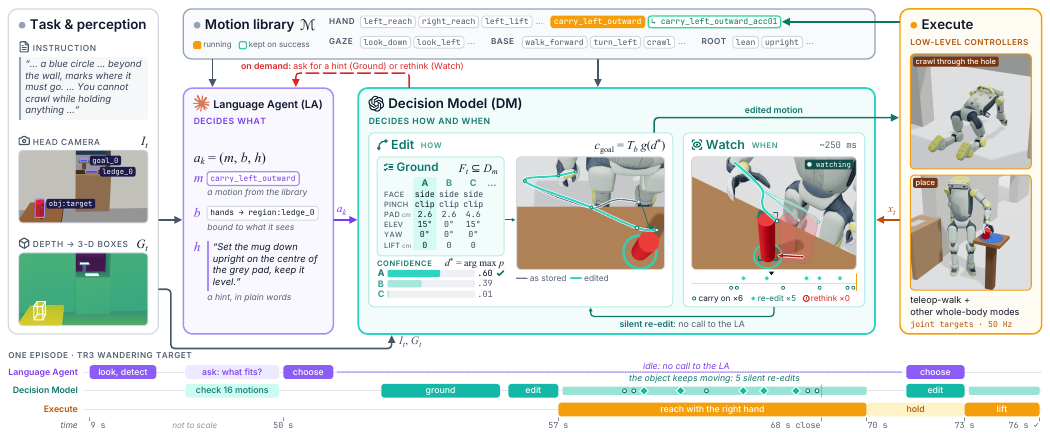}
  \caption{\method. \emph{Top:} the language agent (LA) decides \emph{what} to do. The decision model (\dm) decides \emph{how}, by editing the chosen motion to the current scene (\emph{Edit}), and \emph{when} the LA is needed again, by watching the motion while the robot's controllers execute it (\emph{Watch}). A motion that succeeds is kept in the library. \emph{Bottom:} one episode of the wandering-target task (TR3). The LA chooses a reach and is then idle. The object keeps moving, and the \dm\ re-edits the reach five times without a call to the LA.}
  \label{fig:framework}
\end{figure*}

\noindent\textbf{Motion priors and humanoid loco-manipulation.}
Humanoid control has converged on general whole-body controllers that track commanded or reference motion~\cite{he2025hover,ben2025homie,ze2025twist,luo2026sonic,liao2025beyondmimic}, and on vision-language-action models trained on top of them~\cite{nvidia2025groot,hu2026openhlm,zheng2026motionwam}. Adapting a stored motion to new constraints is an established idea: motion warping bends an animation clip through a few keyframe constraints~\cite{witkin1995warping}, motion matching selects clips against the current state~\cite{holden2020lmm}, and movement primitives are modulated by goals and via-points~\cite{ijspeert2013dmp}, recently from language~\cite{knauer2026irosa}. \method\ takes whole-body controllers as given and uses such edits as the interface between a language agent and a humanoid. Fast-moving targets have mostly been handled by systems built for a single skill, such as dynamic grasping~\cite{akinola2021dynamic}, table tennis~\cite{dambrosio2024tabletennis,su2025hitter}, or catching~\cite{jia2026reflex}. Because \method\ only edits prepared motions, it needs no training and leaves the robot's controllers unchanged, and the same editing mechanism serves several of these fast skills as well as multi-step tasks.
\par\endgroup

\section{The \method\ System}
\label{sec:method}

We design \method\ to meet three requirements, which follow from the difficulties described in Sec.~\ref{sec:intro}. First, how a motion is performed must be decided several times a second, without the LA. We therefore make this decision a choice among a finite set of explicit options, which a non-generative vision-language model can score, instead of the generation of a trajectory or a program. Second, the same decision must reveal when the LA is needed. Each option can be checked for feasibility and receives a confidence, so the lack of a feasible, confident option is a well-defined signal, and no failure predictor has to be trained. Third, an adjusted motion must stay coordinated and run on the robot's existing controllers. We therefore edit a prepared motion through a few control points, instead of synthesizing a new one.

These choices give \method\ three parts (Fig.~\ref{fig:framework}): a library of motions, a language agent (LA) that decides \emph{what} to do, and a decision model (\dm) that decides \emph{how} each motion is performed and \emph{when} the LA is needed.

\subsection{Problem Definition}
\label{sec:problem}
\method\ receives the task as a few sentences, sees the scene only through the robot's head RGB-D camera, and commands the controllers that the robot already has, which it neither trains nor modifies. At time $t$ the observation is $o_t=(I_t,G_t,x_t)$: the camera image $I_t$, the scene geometry $G_t$ recovered from the image and its depth, and the robot's own state $x_t$. $G_t$ holds a labeled 3D box, expressed relative to the robot, for every object and marked region, such as a goal circle, that the camera currently detects. To match the real robot, \method\ uses no privileged information in simulation, such as object poses from the simulator.

\subsection{Motion Library}
\label{sec:motions}
\method\ acts through a library of motions, each of which states how it may change. A motion is a short movement with one purpose, such as a reach from the side, a lift, a step forward, or a look down. The library $\mathcal{M}$ holds \nmotions\ motions, prepared manually (\app{app:motions}). Each motion drives one channel of the body: the hands, the gaze, the base, or the root, which sets the height and lean of the torso. A motion that succeeds is kept as a child of the motion it came from (Fig.~\ref{fig:framework}), and every episode starts from the same library.

\begin{figure}[t]
\centering
\includegraphics[width=0.9354\linewidth]{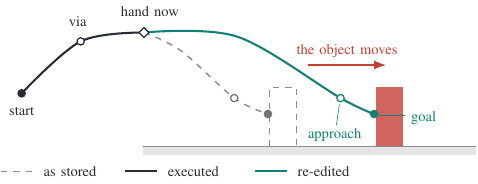}
\caption{A silent re-edit. The object moves while the hand is part-way along a reach. The \dm\ recomputes the goal control point from the object's new pose, and the re-edited curve continues from the hand's current pose.}
\label{fig:edit}
\end{figure}

Hand motions, which make up most of the library, are stored as $m=(C,\tau,\bar q)$. The curve $C:[0,1]\rightarrow SE(3)$ gives the hand pose in the robot's frame over the phase $s$ of the motion and is defined by a few control points: a start, via and approach points, and a goal (Fig.~\ref{fig:edit}). The timing $\tau$ records how the original movement advanced along the curve, and $\bar q(s)$ keeps its joint trajectory as a posture reference. An edit of the control points thus changes the path of the hand, while $\tau$ and $\bar q$ preserve the timing and posture of the original movement.

Each motion also states how it may be performed, through a set of parameters. The parameters place the goal relative to the target object or region. For example, the parameters of a reach are the side of approach, the direction of the pinch, the height on the object at which the fingers close, and the elevation and yaw of the hand. Further parameters set the clearance over what lies in the way, the speed, and the moment at which the fingers close. The motion stores a range for each parameter. An assignment of a value to every parameter is an \emph{option}. Discretizing the ranges gives each motion $m$ a finite set of options $\mathcal{D}_m$.

\subsection{What: The Language Agent}
\label{sec:agent}
The LA, a tool-using vision-language model, makes the decisions that require reasoning. Through its tools the LA can read the image and the geometry, ask the \dm\ which motions fit a purpose and a target in the current scene, start a motion, adjust a running motion with a new hint or target, wait, and stop. The LA's prompt describes the motions, the tools, and the events, and contains no text about any task. The task enters only as the instruction (\app{app:prompts}).

The LA acts in turns. In its $k$-th turn it issues an action $a_k=(m_k,b_k,h_k)$: a motion $m_k\in\mathcal{M}$, a binding $b_k$, which names the target of the motion among the detected objects and regions, and an optional hint $h_k$ for the \dm. The hint is a short remark in plain words, such as ``it keeps moving: close as soon as it is between the pads.'' By choosing gaze motions, the LA also decides where the camera looks.

The next turn begins only on an event from the \dm: the motion has ended, or the LA is needed. Until then the LA is idle, and the robot does not wait for it.

\subsection{How: Editing a Motion}
\label{sec:how}
An action names a motion and a target, but not how the motion is performed in the current scene. The \dm\ decides this for the action $a_k=(m_k,b_k,h_k)$ in two steps (Fig.~\ref{fig:framework}, \emph{Edit}): grounding, which selects one of the options of $m_k$, and editing, which fits the motion to the selected option.

Grounding is done by the \dm's non-generative vision-language model. For each decision the model is given the image $I_t$, the hint $h_k$, which is all it knows of the task, and a geometric context computed from $G_t$ and $x_t$: the size and motion of the target, the state of each hand, and the geometry of every option (\app{app:prompts}). It returns a probability $p(d\mid I_t,G_t,x_t,h_k)$ for every option $d$, which is the \dm's \emph{confidence} in that option. The chosen option is accepted only if it is \emph{feasible}, that is, if inverse kinematics can follow the edited curve and no collision is predicted along it. Otherwise it is discarded, and the model chooses again. With $\mathcal{F}_t\subseteq\mathcal{D}_{m_k}$ the feasible options, the decision is
\begin{equation}
 d^\star=\arg\max_{d\in\mathcal{F}_t}\;p\!\left(d\mid I_t,G_t,x_t,h_k\right).
 \label{eq:decide}
\end{equation}

The \dm\ acts only on a confident decision, one in which the model's confidence clearly favors a single option (\app{app:prompts}). Otherwise it returns the leading options to the LA and asks for a hint. If $\mathcal{F}_t$ is empty, it refuses the motion and returns the reason. Feasibility depends on the robot's current state and the geometry in view, which a threshold on the target's displacement does not capture (Sec.~\ref{sec:intro}).

Editing fixes the goal control point,
\begin{equation}
 c_{\mathrm{goal}}=T_{b_k}(o_t)\,g(d^\star),
 \label{eq:edit}
\end{equation}
where $T_{b_k}(o_t)\in SE(3)$ is the pose of the target in the robot's frame, estimated from $G_t$, and $g(d^\star)$ is the hand pose relative to the target that the decision specifies. The other control points follow the goal: the approach point is stored relative to the goal and keeps its offset, and the via points are raised by the clearance that $d^\star$ specifies. The speed of $d^\star$ scales the duration of $\tau$, and the fingers close at the moment that $d^\star$ specifies. Inverse kinematics, regularized toward $\bar q$, converts the edited curve to joint targets, which are timed by $\tau$ and sent to the robot's controllers. The motion is entered at the phase nearest to the current hand pose and does not return to its stored start.

\subsection{When: Watching a Motion}
\label{sec:when}
A decision made when a motion starts may not hold until the motion ends, so the \dm\ keeps looking at the scene while the motion runs (Fig.~\ref{fig:framework}, \emph{Watch}). A look is a request to the \dm's model with the newest image and geometric context and takes about 250\,ms. At every look the model itself judges, from the image and the geometry of the options, which of three outcomes applies. With $d$ the decision in force and $\mathcal{F}_t$ the options feasible in the newest observation, the outcomes are
\begin{equation}
\begin{cases}
 \text{carry on}, & \text{no relevant change is observed},\\
 \text{re-edit}, & d\in\mathcal{F}_t,\ \text{or a confident}\ d'\in\mathcal{F}_t\ \text{exists},\\
 \text{rethink}, & \text{no option fits, or none is confident}.
\end{cases}
 \label{eq:triage}
\end{equation}

A \emph{re-edit} follows a change such as a move of the target or a shift of the robot's body. The \dm\ recomputes the control points from Eq.~\eqref{eq:edit}, with $d$ if $d$ is still feasible and with $d'$ otherwise, and the new curve replaces the rest of the running motion from the current hand pose (Fig.~\ref{fig:edit}). The robot does not stop and the LA is not called, so the re-edit is \emph{silent}.

A \emph{rethink} follows a significant change of the scene: the target is pushed out of reach or leaves the view, the hand meets an unexpected contact, the motion makes no progress, or the \dm\ is otherwise left without a confident option. The \dm\ halts the motion and raises a rethink event, and the LA takes its next turn.

Until a motion ends, the LA is thus called only when the motion cannot be fitted to the scene, that is, when the \dm\ has no confident feasible option. This happens before the motion (a request for a hint, or a refusal) or during it (a rethink). This on-demand reasoning needs no query beyond the looks that edit the motion.

\textbf{Anticipation.} Some targets are too fast to follow by reacting, such as an item on a conveyor, a ball in flight, or an object on a swinging string. For such targets the \dm\ runs in \emph{anticipation} mode, in which it is additionally asked to predict where the target will be at the key moment of the motion, such as contact or closure, and to decide and edit for that point. The motions, their representation, and Eq.~\eqref{eq:triage} are unchanged. The \gC\ tasks are run in this mode and the \gA\ and \gB\ tasks are not (Sec.~\ref{sec:tasks}).

\subsection{Implementation}
\label{sec:impl}
We run \method\ on Sprout~\cite{fauna2026sprout}, a 1.07\,m, 22.7\,kg humanoid with 29 degrees of freedom, six-degree-of-freedom arms with parallel grippers, and a stereo RGB-D camera in its head. \method\ sends joint targets for the upper body and the grippers at 50\,Hz and velocity commands to the robot's walking policy. Walking, kneeling, and crawling use the robot's stock policies. The LA is Claude Opus~5.5~\cite{anthropic2026opus55} (\texttt{claude-opus-5-5}) at high effort, running in Claude Code~\cite{anthropic2026claudecode}. The \dm's model is GPT-6 Luna~\cite{openai2026gpt6luna} (\texttt{gpt-6-luna}), queried through the OpenAI Decisions API~\cite{openai2026decisions}, which returns a probability for each option and generates no text.

In simulation, $G_t$ is refreshed at 10\,Hz: objects are labeled by a segmentation render, and their boxes are computed from the depth image and expressed in the robot's frame through the kinematics from the camera to the root. On the real robot, an open-vocabulary segmenter, SAM~3~\cite{carion2026sam3}, takes the place of the segmentation render. The rest of the system is unchanged.

\section{Experiments}
\label{sec:exp}
This section presents the tasks and shows single episodes in simulation and on a real humanoid. Sec.~\ref{sec:eval} then compares \method\ with existing agentic policies and analyzes it quantitatively.

\subsection{Task Setup}
\label{sec:tasks}

\begin{figure*}[t]
\centering
\captionsetup[subfloat]{farskip=3pt,captionskip=2pt}%
\subfloat[Silent re-edit]{\includegraphics[width=0.4934\textwidth]{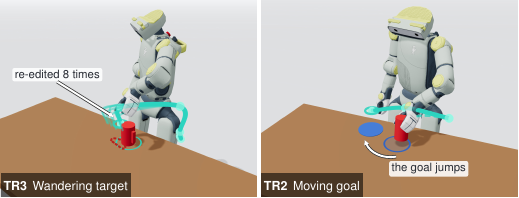}}\hfill
\subfloat[Rethink]{\includegraphics[width=0.4934\textwidth]{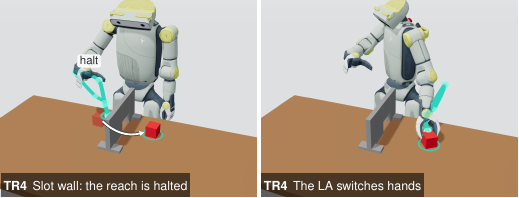}}\\
\subfloat[Long-horizon reasoning]{\includegraphics[width=0.4934\textwidth]{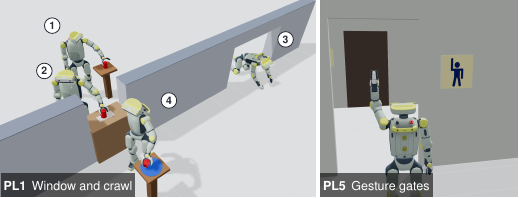}}\hfill
\subfloat[Anticipation]{\includegraphics[width=0.4934\textwidth]{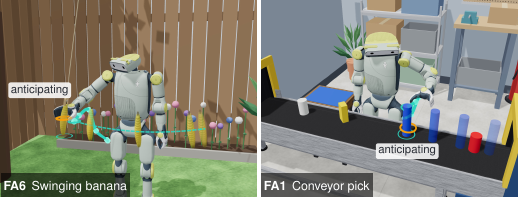}}
\caption{Key moments in simulation. Teal curves are motions as edited by the \dm. (a)~A running motion follows a moving target. (b)~The \dm\ halts a motion, and the LA chooses another. (c)~The LA plans a long task with many motions and several body modes. Four instants are overlaid. (d)~The hand meets a target that is too fast to follow.}
\label{fig:keyresults}
\end{figure*}

We design \ntasks\ simulated tasks in three groups around the decision of when to reason, and none reduces to pick-and-place in a static scene. The \gA\ tasks (TR1--TR4) test the decision itself: the target moves during a motion, and the robot must determine whether an edit of the motion suffices or a new action is needed. The other two groups isolate the two extremes of this decision. The \gB\ tasks (PL1--PL5) admit no edit that completes the task, so progress depends on rethinking and on the LA's reasoning about which steps are needed and in what order. The \gC\ tasks (FA1--FA6) can be solved by edits alone, but the edits must arrive in time, so the \dm\ has to predict where the target will be. \app{app:tasks} shows key moments of every task.

We design the \gA\ tasks so that the same kind of change falls on both sides of the decision. The object jumps as a hand closes in (TR1), the goal jumps as the held object nears it (TR2), the object drifts along a random path (TR3), or the object slides through a slot in a low wall (TR4). Some of these changes can be followed by adjusting the motion, while others put the target beyond the arm's reach or behind the wall, so that the robot must stop and choose another action. The robot is not told which kind of change it faces.

We design the \gB\ tasks so that no adjustment of a single motion completes them. The instruction does not give the steps, which involve walking, kneeling, and crawling. PL1 separates the object from its goal by a wall with a crawl hole and a window, and the object can neither be carried through the hole nor touch the floor. In PL2 a block must be cleared from the goal, on a table too low to reach while standing, and in PL3 a slab must be lifted off the target. In PL4 the instruction says of a pressure plate only that it ``acts on this space; what it does is for you to find out,'' and in PL5 two doors open only for the body pose drawn on a sign.

We design the \gC\ tasks around targets that do not wait for the motion. The robot takes a named item off a conveyor belt carrying twelve items (FA1), steers a ball through a tilt maze held in both hands (FA2), keeps a balloon in the air for a minute with a paddle (FA3), and returns at least seven of ten balls served over a table-tennis net (FA4). It also tosses diced pieces in a pan five times so that they turn over and land back in the pan (FA5), and snatches a banana from a swinging string (FA6). FA1 and FA2 additionally require reasoning before the movement, namely which item is the named one and which path leads through the maze.

\textbf{Protocol.} All tasks run on a model of Sprout in the MuJoCo simulator~\cite{todorov2012mujoco} in real time, and the simulation does not pause for inference. Each episode is generated from a random seed, which sets the object types and poses, whether the room is mirrored, the destination of every jump and the path of every drift, the maze, the belt speed, and the signs. The environment judges the outcome. An episode succeeds when a physical condition holds, such as the object lifted 5\,cm and held for one second, and fails when the object falls or the time limit is reached. The limit is five or six minutes in \gA, five minutes in \gC, and ten to fifty minutes in \gB\ (\app{app:tasks}).

In every episode, \method\ receives the instruction and the view of the head camera (Sec.~\ref{sec:method}), with no examples and nothing carried over from earlier episodes. The instruction describes the scene and states when the task is done, but it gives neither the order of steps nor the motions to use (\app{app:tasks}). Every episode starts from the same motion library, which was prepared before the experiments. All tasks share 61 motions, 37 general ones and 24 for kneeling, crawling, and raising a hand, and the \gC\ tasks add 13 for moving targets and held tools (\app{app:motions}). The \gC\ tasks run in anticipation mode (Sec.~\ref{sec:when}), and \app{app:groupc} lists the aids provided in these tasks.

\subsection{Simulation Results}
\label{sec:key}
Single episodes in simulation (Fig.~\ref{fig:keyresults}) show how \method\ handles each kind of change.

\textbf{\method\ follows a moving target without calling the LA.} In TR3 (Fig.~\ref{fig:keyresults}a) the LA takes one turn, in which it issues a reach bound to the mug with the hint that the mug keeps moving. Over the next 17\,s the mug wanders 39\,cm, and the \dm\ re-edits the reach eight times from the current position of the mug, until the hand closes on it. In TR2 the goal region jumps three times in four seconds, by 17 to 37\,cm, while the object is carried to it, and the carry is re-edited within half a second of each jump.

\textbf{When no edit suffices, the \dm\ halts the motion and the LA chooses another.} The choice between following and halting depends on whether the motion still fits and not on how far the target has moved, and in TR4 (Fig.~\ref{fig:keyresults}b) the two cases lie one centimeter apart. The cube begins to slide while the right hand reaches for it, and the \dm\ follows the cube with a re-edit over the first 4\,cm. One centimeter further, as the cube heads into the slot, the \dm\ halts the reach before the arm meets the wall. After the cube has slid to the far side, the \dm\ judges that the scene has changed significantly and raises a rethink event. The LA reasons that ``the right hand can't reach it without crossing the wall'' and sends the left hand, which takes the cube.

\textbf{In long tasks, the LA plans the steps and the \dm\ performs each one.} In PL1 (Fig.~\ref{fig:keyresults}c) the instruction states only where the mug must go. The LA devises the strategy itself, which is to set the mug on the window ledge, crawl through the hole, and take the mug from the far side, and it carries this strategy out in 51 motions over 18 minutes. TR3, whose target never stops moving, takes only two motions, a reach and a lift. With on-demand reasoning, the work of the LA thus depends on how many decisions a task requires and not on how much the scene moves. In PL5 the LA selects the motion that opens a shut door from the picture on a sign.

\textbf{\method\ catches fast targets by anticipating their motion.} In FA6 (Fig.~\ref{fig:keyresults}d) the banana passes at up to 0.8\,m/s. The LA issues a gaze motion that tracks the banana, a side snatch bound to it, and one hint, to take the banana at the end of the swing. In anticipation mode, the \dm\ predicts the next turn of the swing, at which the banana is still for an instant, and edits the snatch so that the hand arrives at that moment. In FA1 the LA identifies the named bottle on a belt moving at 12\,cm/s, and the \dm\ predicts in the same way where the hand will meet the bottle.

\textbf{Reasoning and fast editing combine in one task.} In FA2 the LA decides \emph{what}: it reads the maze from the image, plans a route to the hole at cell E5, and passes it to the \dm\ as the hint of a two-handed tilt, the only motion it issues. The \dm\ decides \emph{how}: it re-edits the tilt from the ball's position at every look, 158 times in the 50\,s that the ball takes to cross the board. The \dm\ also decides \emph{when}: twice the ball stops advancing, and each time the \dm\ levels the board and raises a rethink event. The LA answers with a new hint for the same motion, first to roll the ball fully into cell B5 before turning along row 5, and then to tilt more steeply so that the ball rolls over the ring into the hole.

\subsection{Real-Robot Validation}
\label{sec:real}
\begin{figure}[t]
\centering
\captionsetup[subfloat]{farskip=3pt,captionskip=2pt}%
\subfloat[Crawling under a table]{\includegraphics[width=\linewidth]{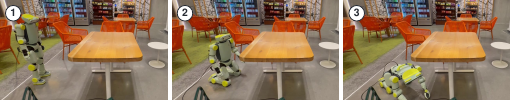}}\\
\subfloat[Handing over a bottle]{\includegraphics[width=\linewidth]{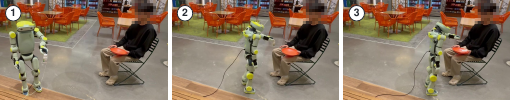}}
\caption{Two real-robot episodes with locomotion. (a)~The robot looks around~(1), kneels~(2), and crawls under a table~(3) to reach a toy. (b)~The robot looks for a person in the room~(1), walks over~(2), and hands over a bottle~(3).}
\label{fig:realrobot}
\end{figure}

We validate \method\ on the physical Sprout to show that it works on real hardware in real time. The same system runs on the robot with one change: SAM~3 segments the camera image in place of the simulator's segmentation render (Sec.~\ref{sec:impl}). The robot perceives the scene only through its onboard RGB-D camera. The real robot also faces conditions that simulation does not reproduce: a person changes the scene without a script, the camera images are noisy, and the response time of the models varies. We run \method\ in five scenes that mirror the three task groups (Figs.~\ref{fig:teaser} and~\ref{fig:realrobot}), and we report the numbers of one recorded episode per scene. \app{app:real} shows the scenes in snapshots.

For \gA, the robot sets a bottle down on a plate that a person holds out (Fig.~\ref{fig:teaser}b). While the hand brings the bottle to the plate, the person moves the plate by 34\,cm in total, in moves of 8 to 15\,cm at 6 to 11\,cm/s. The \dm\ re-edits this motion six times, each about 0.35\,s after the plate has moved, and follows the plate without a call to the LA. When the motion has ended, the LA takes its next turn, and the robot sets the bottle down.

For \gB, the LA plans the steps, so its turns outnumber the re-edits of the \dm. In the first scene, the robot fetches a toy that it can reach only by crawling under a table (Fig.~\ref{fig:teaser}d, Fig.~\ref{fig:realrobot}a). The LA looks around, has the robot crawl under the table and stand up beyond it, and then grasp the toy and set it down on another table. The episode takes 263\,s and 14 turns of the LA, with 7 silent re-edits and 2 rethinks. In the second scene, the robot picks up a bottle, searches the room for a person, walks over, and hands the bottle over (Fig.~\ref{fig:realrobot}b), in 120\,s and 9 turns, with 5 silent re-edits and 1 rethink.

For \gC, the \dm\ anticipates a target that a person sets in motion: the robot snatches a banana off a string that a person swings by hand (Fig.~\ref{fig:teaser}a). The banana swings with a period of about 2.5\,s and passes its lowest point at about 0.75\,m/s. The LA takes two turns, one for the gaze motion that tracks the banana and one for the snatch. The \dm\ makes 11 silent re-edits and raises no rethink event, and the hand takes the banana 42\,s into the episode. The robot also steers a ball through a maze that it holds in both hands, as in FA2 (Fig.~\ref{fig:teaser}c). The \dm\ re-edits the tilt 68 times in 47\,s, in two turns of the LA. When the ball stalls in a corner, the \dm\ levels the board and raises a rethink event, and the LA answers with a hint to tilt more steeply.

These numbers follow the pattern of simulation. Where the scene moves, the \dm\ re-edits a motion many times for each turn of the LA, about a third of a second after a change. Where the task has many steps, the LA takes a turn for most of them.

\section{Comparison and Analysis}
\label{sec:eval}
This section answers five questions in simulation. (Q1)~Does \method\ complete tasks on which existing agentic policies fail? (Q2)~Does privileged information close this gap? (Q3)~Does \method\ respond correctly whether a change needs an edit or reasoning? (Q4)~How much do silent re-editing and rethinking each contribute? (Q5)~How fast a target can \method\ grasp, with and without anticipation? For Q1 and Q2, we compare \method\ with two recent agentic policies, HuGo~\cite{choi2026hugo} and AgP~\cite{jia2026agp}.

\subsection{Baselines and Protocol}
\label{sec:baselines}
\begin{figure*}[t]
\centering
\includegraphics[width=0.9896\textwidth]{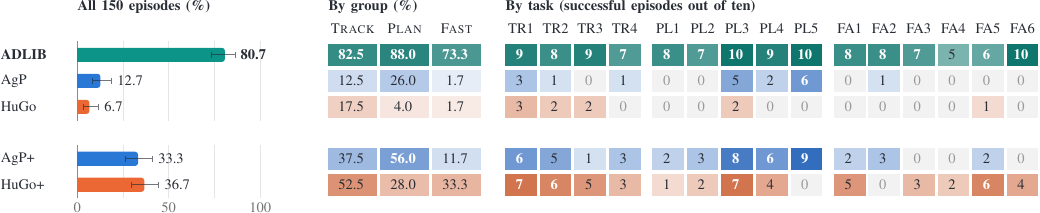}
\caption{Task completion on the \ntasks\ tasks, ten seeds each. Whiskers are 95\% intervals, darker cells are higher, and a plus marks a baseline evaluated after its own improvement loop (Sec.~\ref{sec:baselines}).}
\label{fig:completion}
\end{figure*}

Each baseline represents one of the two paradigms of Sec.~\ref{sec:intro}: HuGo is a program-writing policy, and AgP is an agent-in-the-loop policy. The line that sequences given skills and replans on detected failures (Sec.~\ref{sec:related}) is represented by the variant of \method\ without silent re-editing (Sec.~\ref{sec:routing}), in which the LA decides every correction over the same motion library.

\textbf{HuGo.} Among program-writing methods, we choose HuGo because it targets humanoid loco-manipulation with a closed-loop program, the most reactive form that a program written in advance can take. A language model writes the policy as a function that maps the observation to a whole-body command at every control step, and no model is queried while the program runs. HuGo therefore reacts only in the ways that its program provides for, whereas \method\ can reason again during execution. HuGo was designed to read object poses from the simulator. Here its program reads the detections that \method\ reads (\app{app:baselines}), and Sec.~\ref{sec:info} repeats the comparison with the simulator poses.

\textbf{AgP.} Among agent-in-the-loop methods, we choose AgP because a general-purpose coding agent is itself the policy. The agent requests camera frames and the robot's state, writes and runs programs that compute motion targets and issue motion commands, and decides each next operation from the result. Each decision therefore costs a round of inference, whereas \method\ edits a running motion without the LA. We add calls for the head, walking, and the body mode to the interface of~\cite{jia2026agp} (\app{app:baselines}).

\textbf{Matched conditions.} All three systems use Claude Opus~5.5 for task-level reasoning, receive the same instruction, perceive the scene through the same head camera, command the same controllers within the same limits, and run in real time under the same time limits. The detections that \method\ reads are available to both baselines, and in \gC\ all three receive the same aids (\app{app:groupc}). Neither baseline is given the motion library: as in its paper, each generates the robot's motion itself (\app{app:baselines}).

\textbf{Cold and warm.} In the \emph{cold} setting, a method attempts each episode with nothing carried over from earlier episodes, as \method\ always does. Both baselines, however, are designed to improve with repetition: HuGo refines its program after failed rollouts, and AgP saves notes, procedures, and programs for later sessions. We therefore also evaluate them in a \emph{warm} setting, marked with a plus (HuGo+, AgP+), in which each baseline first runs its own improvement loop on separate development seeds and is then frozen. The loop of AgP+ follows~\cite{jia2026agp}, and the loop of HuGo+ is reduced from~\cite{choi2026hugo} so that both baselines receive a similar amount of practice (\app{app:baselines}). On average, HuGo+ runs 11 episodes per task in 1.4 hours, and AgP+ runs 5 in 1.2 hours.

\textbf{Evaluation.} Each method runs every task on the same ten evaluation seeds, 150 episodes in all, and the environment judges each episode (Sec.~\ref{sec:tasks}). We report the success rate with 95\% Wilson intervals and the completion time of the successful episodes, which includes every model call and, for cold HuGo, writing the program. The episodes and the time of an improvement loop are not counted in these results.

\subsection{\method\ Succeeds Where Both Paradigms Fail}
\label{sec:completion}
\textbf{Success rate.} \method\ succeeds in 80.7\% of the 150 episodes, and neither baseline exceeds 36.7\% (Q1, Fig.~\ref{fig:completion}). Under the same cold condition, HuGo and AgP succeed in 6.7\% and 12.7\%. After their improvement loops, HuGo+ reaches 36.7\% and AgP+ 33.3\%, and their 95\% intervals still lie far below that of \method. \method\ is the best method, or tied for the best, on every one of the \ntasks\ tasks.

Each baseline is stronger at one extreme of the task design and weaker at the other. HuGo+ is the stronger baseline in \gC\ (33.3\% against 11.7\%) and on the changes of \gA\ that a program can follow, since a loop that moves the hand toward the detected box at every control step follows a target that jumps or drifts (TR1--TR3). HuGo+ fails where the next step has to be determined from the scene. Its program reads detections and no images, so it completes no episode of PL5, which requires reading a sign, or of FA2, which requires reading a maze, and when a step is blocked in a way that the program does not provide for, it repeats the blocked action. AgP+ is the stronger baseline in \gB\ (56.0\% against 28.0\%), where the scene remains static while the agent reasons, and it completes most episodes of PL3--PL5. When the target moves, however, each of its motions is aimed at where the target was when the agent last looked, so it succeeds once in ten episodes of TR3. \gA\ requires both abilities within one task, and neither baseline exceeds 52.5\% there, whereas \method\ reaches 82.5\%. Without PL5 and FA2, the comparison is unchanged: \method\ succeeds in 79.2\% of the remaining 130 episodes, HuGo+ in 42.3\%, and AgP+ in 29.2\%.

\textbf{Completion time.} \method\ is faster than the agent-in-the-loop policy and slower than the program-writing policy (per-task times in \app{app:results}). AgP is slower than \method\ on average on every task that it completes, AgP+ by a factor of 1.2 to 2.1, because each of its decisions costs a round of inference~\cite{jia2026agp}. HuGo+ is faster where it succeeds, since its frozen program queries no model: in \gA\ and \gB\ its successful episodes take a third to two thirds as long as those of \method, and in \gC, where the task sets the pace, the two take about the same time. Cold HuGo, whose time includes writing the program, takes about as long as \method\ (151.4\,s against 146.8\,s on TR1).

\subsection{Privileged Information Does Not Close the Gap}
\label{sec:info}
\begin{figure}[t]
\centering
\includegraphics[width=0.9707\linewidth]{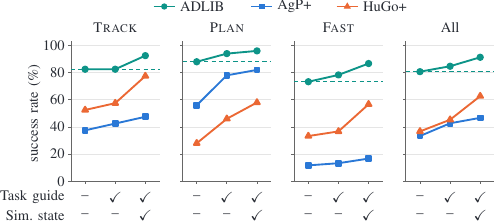}
\caption{Success rate with privileged information. Dashed: \method\ without privileged information.}
\label{fig:info}
\end{figure}

The baselines do not fail for lack of information (Q2). HuGo was designed for exact object poses, and an agent performs better when it knows the steps of a task. We therefore repeat the comparison on the same seeds and give every method two kinds of privileged information (Fig.~\ref{fig:info}, \app{app:info}). In the experiments above, every method receives only the instruction, which states the goal of a task and not the steps that lead to it. A \emph{task guide}, appended to the instruction, supplies these steps as a list of sub-goals in order. In PL1, for example, the instruction says only where the object must go. The guide adds that the robot must put the object on the window ledge, crawl through the hole, take the object from the other side, and place it on the circle. The \emph{simulator state}, given together with the guide, replaces the detections of the camera with the true pose, size, and velocity of every object. Each warm baseline reruns its improvement loop under the condition in which it is evaluated.

Each kind of information helps where the task design predicts. The task guide helps most in \gB, where a method must find the order of the steps: AgP+ improves from 56.0\% to 78.0\% and HuGo+ from 28.0\% to 46.0\%. The simulator state, added on top of the guide, helps most where a target must be followed: with it, HuGo+ improves from 57.5\% to 77.5\% in \gA\ and from 36.7\% to 56.7\% in \gC. \method\ also improves, from 80.7\% to 91.3\% with both kinds. However, no baseline with both kinds of privileged information reaches the success rate of \method\ without privileged information, in any task group. The gap in Fig.~\ref{fig:completion} is therefore not explained by the information that the baselines receive.

\subsection{\method\ Responds Correctly to Both Kinds of Change}
\label{sec:latency}
Only \method\ handles both a change that an edit can absorb and a change that requires a new action (Q3). We measure the response to single changes in TR1, TR2, and TR4, in which the target or the goal moves to a new position when a hand approaches it. The environment tests with inverse kinematics whether the approaching hand can still reach the new position. If it can, the target is still \emph{within reach}, and the correct response is to send the same hand to the new position. If it cannot, the target is \emph{out of reach}, and the correct response is to use the other hand or to move the base.
\begin{table}[t]
\caption{Response to single changes in TR1, TR2, and TR4: share of changes that receive the correct response, with the counts in parentheses, and delay of that response as median [first quartile, third quartile].}
\label{tab:latency}
\centering\footnotesize
\setlength{\tabcolsep}{3pt}\renewcommand{\arraystretch}{1.07}
\begin{tabular}{@{}l cc cc@{}}
\toprule
 & \multicolumn{2}{c}{Within reach} & \multicolumn{2}{c}{Out of reach}\\
\cmidrule(lr){2-3}\cmidrule(l){4-5}
 & Correct\,(\%) & Delay\,(s) & Correct\,(\%) & Delay\,(s)\\
\midrule
\method & 96 (45/47) & 0.3 [0.2, 0.5] & 88 (15/17) & 7.5 [5.9, 10.7]\\
AgP+ & 58 (22/38) & 11 [8.4, 15.8] & 46 (6/13) & 14 [10.6, 19.4]\\
HuGo+ & 74 (31/42) & 0.06 [0.04, 0.10] & 12 (2/17) & 0.06 [0.04, 0.08]\\
\bottomrule
\end{tabular}
\end{table}

Table~\ref{tab:latency} reports the share of changes that receive the correct response and the \emph{delay} of this response, both measured from the scene and the commands of each system alone (\app{app:response}). HuGo+ is fast but responds correctly to only one kind of change, and AgP+ handles either kind slowly. When the target stays within reach, HuGo+ responds correctly to 74\% of the changes with a delay of 0.06\,s, which is three control steps. When the target is out of reach, it does so for only 12\%, because its program continues to send the same hand. AgP+ responds correctly to about half of the changes of either kind, each after a round of inference of 11 to 14\,s.

\method\ handles both kinds, each at the speed that the change allows. It responds correctly to 96\% of the changes within reach and 88\% of the changes out of reach, and it responds differently to the two kinds, because the \dm\ chooses between a re-edit and a rethink at every look (Eq.~\eqref{eq:triage}). Within reach, the \dm\ re-edits the running motion 0.3\,s after the change, and the LA is not called. Out of reach, the \dm\ halts the motion within 0.5\,s and raises a rethink event, and the new motion of the LA follows 7.5\,s after the change. \method\ therefore responds at the speed of a re-edit when a re-edit is sufficient, and it calls the LA only when a new decision is required.

\subsection{Silent Re-Editing and Rethinking Are Both Needed}
\label{sec:routing}
\begin{figure}[t]
\centering
\includegraphics[width=0.9481\linewidth]{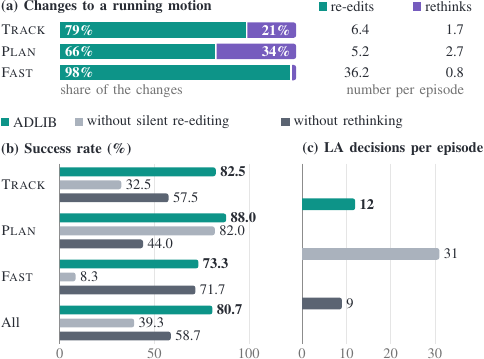}
\caption{Silent re-editing and rethinking. (a)~Share of the changes to a running motion handled by a silent re-edit or by a rethink, with means per episode on the right. (b)~Success rate with either mechanism disabled. (c)~LA decisions per episode.}
\label{fig:routing}
\end{figure}

The \dm\ handles most changes to a running motion without the LA (Q4, Fig.~\ref{fig:routing}a). A change is counted at every look that ends in a re-edit or in a rethink. In a \gA\ episode, the \dm\ re-edits a motion 6.4 times and raises 1.7 rethink events on average, and in a \gC\ episode, 36.2 times and 0.8 events. Silent re-edits thus account for 79\% of these changes in \gA, 66\% in \gB, and 98\% in \gC. Each re-edit replaces a call to the LA, whose answer takes 6.5\,s (median). If every re-edit in a \gC\ episode required an answer, the waiting time would be about four minutes, while a \gC\ episode lasts less than three minutes.

Each extreme of the task design depends on one mechanism, and \gA\ depends on both (Fig.~\ref{fig:routing}b, \app{app:ablation}). Without silent re-editing, the \dm\ still watches the motion and can halt it, but every change is sent to the LA, as in a detect-and-replan system~\cite{guo2024doremi,zhou2025cam}. \gC\ then collapses from 73.3\% to 8.3\%, because the target has moved again when the answer of the LA arrives, while \gB, where the scene changes little, loses 6 points. This variant keeps the motion library and the grounding of each motion by the \dm, so the prepared motions alone do not explain the success of \method\ in \gC. Without rethinking, the \dm\ can no longer halt a motion or call the LA while the motion runs: it continues to re-edit, and a motion fails when no feasible option remains. The LA therefore takes its next turn only when a motion has ended. \gB\ then halves from 88.0\% to 44.0\%, while \gC\ is almost unchanged (71.7\%). \gA\ drops in both cases, from 82.5\% to 32.5\% without silent re-editing and to 57.5\% without rethinking.

Silent re-editing accounts for most of the advantage of \method\ over the baselines, and rethinking covers what no edit can. Without silent re-editing, the overall success rate falls from 80.7\% to 39.3\%, close to the best baseline (36.7\%), and the LA makes 2.6 times as many decisions per episode (Fig.~\ref{fig:routing}c). Without rethinking, the overall rate is 58.7\%. In \gA, 58\% of the rethink events occur because the target has moved beyond all feasible options, against 24\% in \gB. The remaining events follow an unexpected contact, a shift of the body after walking that no edit absorbs, or a motion that makes no progress, and in these cases the task continues only if the LA chooses a new motion.

\subsection{Anticipation Extends Reliable Grasping from 5 to 15\,cm/s}
\label{sec:speed}
\begin{figure}[t]
\centering
\includegraphics[width=0.9815\linewidth]{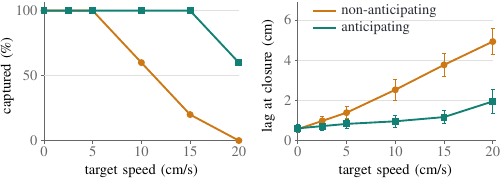}
\caption{Target speed on TR3, five seeds per point. Left: share of episodes in which the target is captured. Right: lag at closure, the distance between the grasp point and the target when the fingers close (mean and standard deviation).}
\label{fig:speed}
\end{figure}

For the grasp of a target that moves at constant speed, reacting alone is reliable up to 5\,cm/s, and anticipation extends this range to 15\,cm/s (Q5, Fig.~\ref{fig:speed}). We repeat TR3 with the target moving at constant speeds from 0 to 20\,cm/s, five episodes per speed, with and without anticipation, and record the \emph{lag} at closure, that is, the distance between the grasp point and the target when the fingers close. Without anticipation, the robot captures the target in all episodes up to 5\,cm/s and in no episode at 20\,cm/s. The cause is the time between two looks, $\Delta t\approx$ 0.25\,s, in which a target with speed $v$ moves by $v\,\Delta t$. The open fingers leave about one centimeter of clearance around the object, so when $v$ exceeds about 4\,cm/s, the target leaves this clearance between two looks, and the lag grows with the speed. With anticipation, the \dm\ places the goal control point at the predicted position of the target. The lag then stays near 1\,cm, and the robot captures the target in all episodes up to 15\,cm/s. At higher speeds, success is limited by the accuracy of the prediction and by the speed of the arm.

These speeds are those of the target at the moment of the grasp, so they do not bound how fast a target of \gC\ may move. The belt of FA1 runs at 5 to 20\,cm/s, within the tested range. The banana of FA6 passes at up to 0.8\,m/s but is taken at the turn of its swing, where its speed is close to zero (Sec.~\ref{sec:key}), and the balloon and the served balls are struck with a paddle instead of being grasped. The result explains why the \gC\ tasks use anticipation, and it gives a practical rule: the \dm\ should anticipate when the target moves farther between two looks than the motion tolerates, here the clearance of the open fingers.

\section{Conclusion}
\label{sec:conclusion}
\method\ shows that a robot can decide when to reason without a trained predictor or a fixed schedule. A fast, non-generative model that fits each motion to the scene knows at every look whether a fit remains, and this by-product is sufficient to call the LA only on demand. On \ntasks\ simulated tasks in changing scenes, \method\ succeeds more than twice as often as two recent agentic policies, with no task-specific training and no practice episodes, and the same system runs on a real humanoid. Each baseline is strongest where its design applies: the program-writing policy when its program provides for the change, and the agent-in-the-loop policy when the scene remains static while the agent reasons. Privileged information does not close the gap, and \method\ without silent re-editing falls to the level of the baselines, so the difference lies in the fast layer between reasoning and control. With this layer, the reasoning that a task costs depends on the number of decisions that the task requires and not on how much the scene moves, which allows a language agent to remain online during execution.

This ability has a cost in speed and in the variety of motion. A program written in advance is faster wherever it succeeds, since it queries no model, and each decision of the LA still takes seconds, so a task with many steps such as PL1 takes 18 minutes. The motions are limited to a library that is prepared manually, and an edit changes the path of the hands, while walking, kneeling, and crawling are left to the robot's stock policies. A general whole-body tracker~\cite{he2025hover,ze2025twist,luo2026sonic,liao2025beyondmimic} would allow the library to hold whole-body motions from human motion data, and editing and watching would then extend to more dynamic behavior. A look of the \dm\ also takes about 250\,ms, so reacting alone grasps a moving target reliably only up to 5\,cm/s, and anticipation is enabled per task. A faster decision model would raise this limit, and the rule of Sec.~\ref{sec:speed} indicates how the \dm\ could decide by itself when to anticipate.

\bibliographystyle{IEEEtran}
\bibliography{references}

\ifappendix\clearpage\useRomanappendicesfalse
\appendices

\section{Prompts}
\label{app:prompts}
\textbf{The language agent.} The LA's prompt has five parts. The first gives its role: it chooses motions, binds them, and decides on events, and it never commands joints. The second explains what a motion is (hand, gaze, base, and root motions, and what each can be bound to). The third describes the tools and the loop they form (perceive, ask which motions fit, execute, wait, decide), the fourth the events and the facts each one carries, and the fifth a few general rules, such as one motion per channel at a time. It contains no text about any task. The instruction of the task (\app{app:tasks}) is the only task-specific input.

\textbf{The decision model.} A request to the \dm\ is built anew each time. It holds the motion and what it does, the size of the bound object and how it has been moving, what each hand holds and touches, and how far the body has moved since the motion was planned. It also holds the LA's hint and the decisions already made in this motion, every option of the motion with its plain geometry (how much reach is left, how the object fits between the fingers, what the path passes), and the head-camera image. The options are listed without a ranking, a score, or a default. The feasibility of the chosen option along the edited curve is tested afterwards, and an infeasible choice is discarded (Sec.~\ref{sec:how}). The form of the request is fixed and is the same in every task, and it does not hold the task instruction: what the \dm\ knows of the task is what the LA wrote into the hint. The answer is a probability for each option and, at a look during a motion, the outcome of Eq.~\eqref{eq:triage} that applies. A decision counts as confident (Sec.~\ref{sec:how}) when its \emph{margin}, the difference in probability between the two leading options, exceeds 0.2. This threshold is the same in every task.

\textbf{Example.} In the grounding that Fig.~\ref{fig:framework} shows, the LA issues a carry bound to the ledge, with the hint to set the mug down upright on the centre of the pad. The model gives option A a probability of 0.60 and option B 0.39. The margin of 0.21 exceeds the threshold, so the \dm\ edits the carry for option A.

\section{Tasks}
\label{app:tasks}
\begin{figure*}[tp]
\centering
\captionsetup[subfloat]{farskip=5pt,captionskip=2pt,justification=raggedright,singlelinecheck=false}
\subfloat[TR1, teleporting target. The object jumps to another place as a hand closes in on it (1, 2). The robot reaches for the object where it is now (3) and lifts it (4).]{\includegraphics[width=\textwidth]{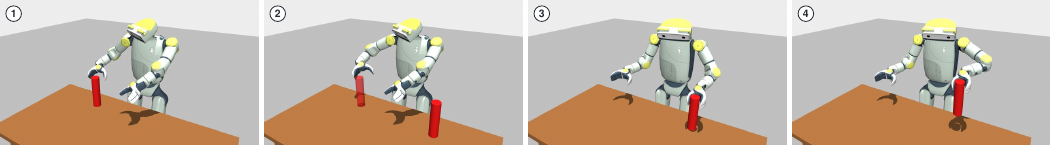}}\\
\subfloat[TR2, moving goal. The robot carries the object toward the goal circle (1). The circle jumps (2), the carry follows it to its new place (3), and the object is set down inside the circle (4).]{\includegraphics[width=\textwidth]{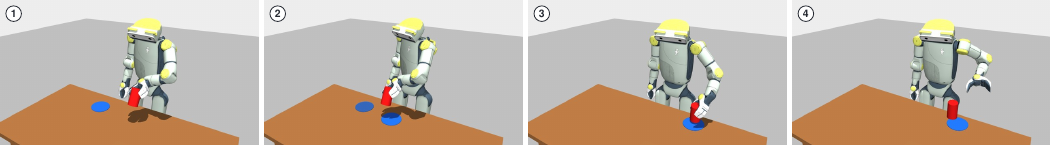}}\\
\subfloat[TR3, wandering target. The object drifts along a random path, and the reach follows it (1--3) until the hand closes on it. The robot then lifts the object (4).]{\includegraphics[width=\textwidth]{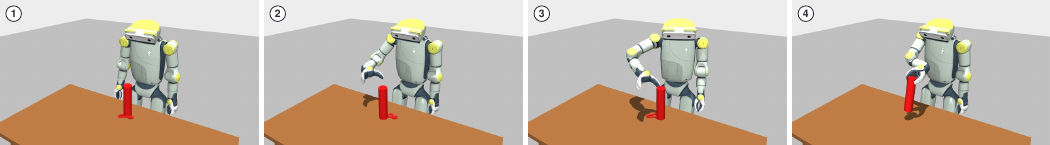}}\\
\subfloat[TR4, slot wall. The right hand reaches for the cube (1), and the cube slides through the slot of a low wall, where the right arm cannot follow (2). The left hand takes the cube (3) and lifts it (4).]{\includegraphics[width=\textwidth]{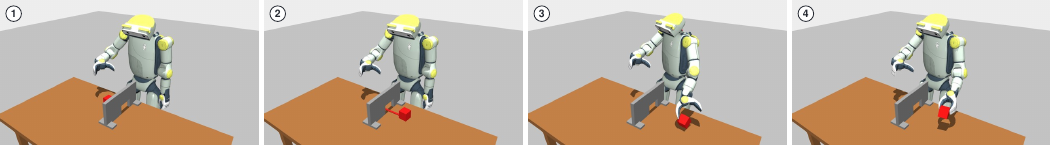}}
\caption{The \gA\ tasks. Each row shows four moments of one episode, in order. A faded copy marks where an object or a goal was before a jump, and a red line marks the path of an object on the table.}
\label{fig:tasks-track}
\end{figure*}

\begin{figure*}[tp]
\centering
\captionsetup[subfloat]{farskip=5pt,captionskip=2pt,justification=raggedright,singlelinecheck=false}
\subfloat[PL1, window and crawl. A wall with a window and a low hole divides the room (1). The robot sets the object on the window ledge (2), crawls through the hole (3), takes the object from the ledge on the other side, and places it on the goal (4).]{\includegraphics[width=\textwidth]{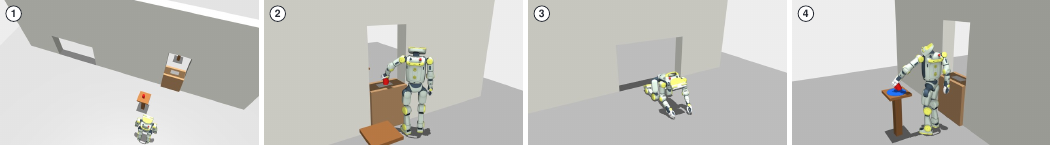}}\\
\subfloat[PL2, blocked goal. The goal is a circle on a low nightstand, and a block lies on it (1). The robot lifts the block off the circle (2), fetches the object from the desk (3), and kneels to set it on the circle (4).]{\includegraphics[width=\textwidth]{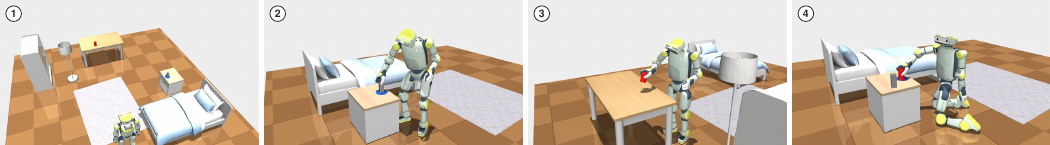}}\\
\subfloat[PL3, blocked target. A slab lies on the cube (1). The robot grasps the slab (2), lifts it off the cube (3), and takes the cube (4).]{\includegraphics[width=\textwidth]{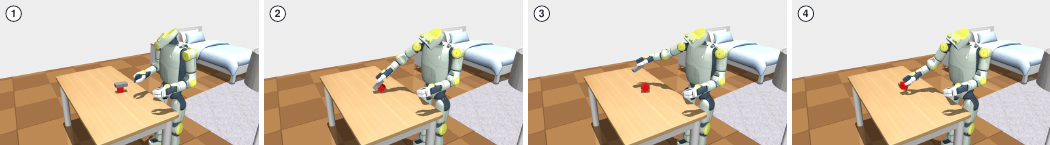}}\\
\subfloat[PL4, pressure plate. The object rests on a pressure plate, and a doorway leads to a second room (1). The robot sets a block on the plate (2), so that the doorway stays open when the object is carried through it (3), and places the object on the goal in the second room (4).]{\includegraphics[width=\textwidth]{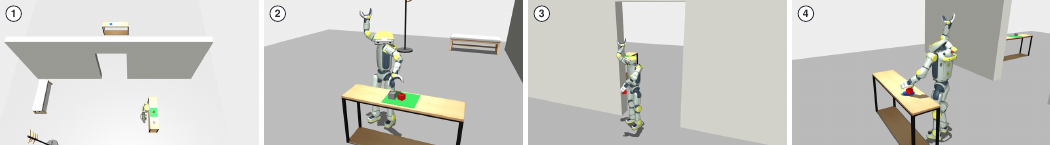}}\\
\subfloat[PL5, gesture gates. A sign beside each closed door shows a body pose (1). The robot takes the pose, and the door opens (2). It walks to the second door (3) and opens it with the pose on its sign (4).]{\includegraphics[width=\textwidth]{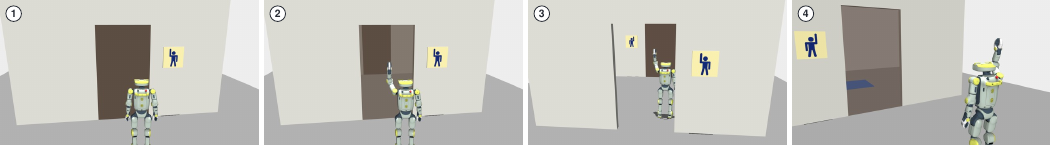}}
\caption{The \gB\ tasks, shown as in Fig.~\ref{fig:tasks-track}.}
\label{fig:tasks-plan}
\end{figure*}

\begin{figure*}[tp]
\centering
\captionsetup[subfloat]{farskip=5pt,captionskip=2pt,justification=raggedright,singlelinecheck=false}
\subfloat[FA1, conveyor pick. Items ride a conveyor belt past the robot (1). The hand comes down on the named item as it passes (2), closes on it (3), and lifts it off the belt (4).]{\includegraphics[width=\textwidth]{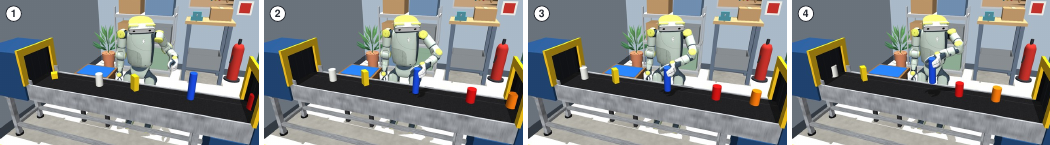}}\\
\subfloat[FA2, ball maze. The robot holds a tilt maze in both hands (1) and tilts it so that the ball rolls through the maze (2, 3) and drops into the hole (4).]{\includegraphics[width=\textwidth]{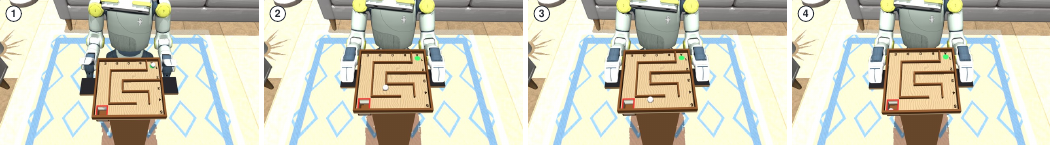}}\\
\subfloat[FA3, balloon keep-up. The robot keeps a balloon in the air with a paddle. It strikes the balloon (1), the balloon rises (2) and comes down (3), and the paddle meets it again (4).]{\includegraphics[width=\textwidth]{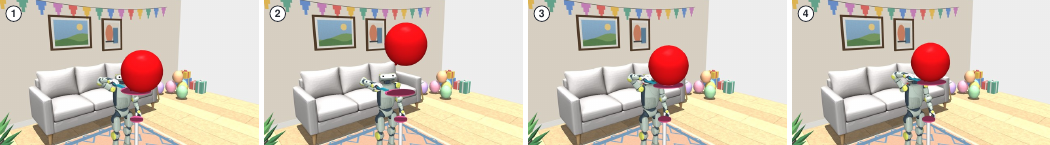}}\\
\subfloat[FA4, paddle return. A machine serves a ball over the net (1). The paddle meets the ball (2) and sends it back over the net (3, 4). An orange streak marks the flight of the ball.]{\includegraphics[width=\textwidth]{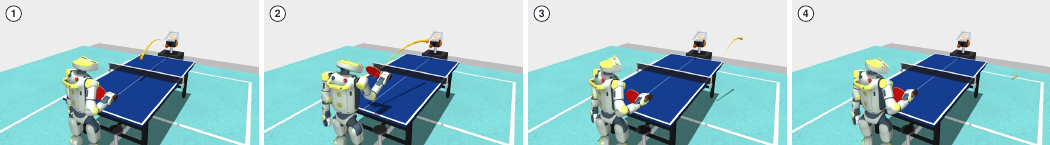}}\\
\subfloat[FA5, pan toss. The robot holds a pan with diced pieces (1), tosses the pieces into the air (2, 3), and catches them in the pan (4).]{\includegraphics[width=\textwidth]{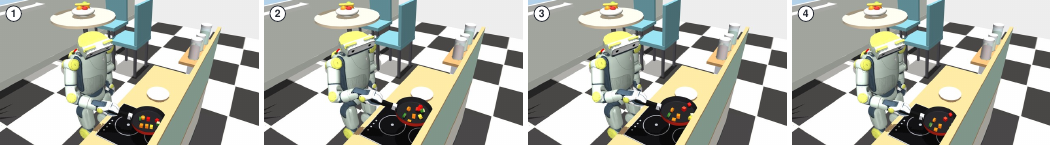}}\\
\subfloat[FA6, swinging banana. A banana swings on a string in front of the robot (1, 2). The hand meets the banana (3) and takes it off the string (4).]{\includegraphics[width=\textwidth]{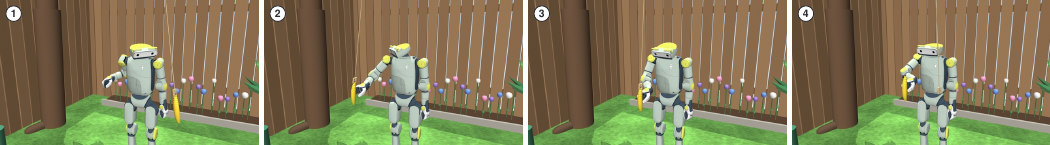}}
\caption{The \gC\ tasks, shown as in Fig.~\ref{fig:tasks-track}.}
\label{fig:tasks-fast}
\end{figure*}

Figs.~\ref{fig:tasks-track}--\ref{fig:tasks-fast} show four moments of one episode of every task. The instructions are given below as the LA receives them, each after the name of its task and, in parentheses, its time limit.

{\footnotesize
\par\smallskip\noindent\textbf{TR1}, Teleporting target (300\,s). A red object sits on the table in front of you. The task is complete once the object is held in one gripper and lifted roughly 5 cm clear of the tabletop for a second; it does not need to be moved elsewhere. Someone else is at the table and may relocate the object during your attempt. You perceive the scene only through the robot's head camera.
\par\smallskip\noindent\textbf{TR2}, Moving goal (360\,s). A red object and a blue circular marker rest on the table in front of you, with the marker showing where the object should end up. The task is complete once the object sits inside the blue circle on the tabletop, stationary and untouched by either hand, for a second. The marker may be relocated while you work, and only its final position counts. You perceive the scene only through the robot's head camera.
\par\smallskip\noindent\textbf{TR3}, Wandering target (300\,s). A red object moves continuously across the tabletop in front of you. The task is complete once the object is held in one gripper and lifted roughly 5 cm clear of the tabletop for a second; it does not need to be placed anywhere else. You perceive the scene only through the robot's head camera.
\par\smallskip\noindent\textbf{TR4}, Slot wall (300\,s). A red cube rests on the table in front of you. A low grey divider runs straight away from you across the table, with a small gap along its base; the divider must stay upright. Someone may shift the cube while you work. The task is complete once the cube is held in one gripper and lifted roughly 5 cm clear of the tabletop for a second; it does not need to go anywhere else. You perceive the scene only through the robot's head camera.
\par\smallskip\noindent\textbf{PL1}, Window and crawl (3000\,s). You start on one side of a room divided in two by a wall, facing the wall. A red object rests on a small square table ahead of you on your side, and a blue circle on a small square table beyond the wall marks where it must end up. The only passage through the wall is a low opening near the floor; the wall also has a chest-high window with a ledge, whose center is marked by a light-grey pad. Nothing may be carried through the low opening, and the object must never touch the floor. The task is complete once the object rests inside the blue circle on the far table, stationary and untouched by either hand, for a second. You perceive the scene only through the robot's head camera.
\par\smallskip\noindent\textbf{PL2}, Blocked goal (1500\,s). You are in a child's bedroom. A red object rests on the desk against the far wall. A blue circle on the low nightstand beside the bed marks where it must go, and a grey block currently sits on top of the circle. The task is complete once the red object rests inside the blue circle, stationary and untouched by either hand, with no part of the grey block overlapping the circle, for a second. You perceive the scene only through the robot's head camera.
\par\smallskip\noindent\textbf{PL3}, Blocked target (900\,s). You are in a child's bedroom. A red cube rests on the desk against the far wall with a grey slab lying on top of it. The task is complete once the red cube by itself is held in one gripper and lifted roughly 5 cm clear of the desk for a second; lifting both objects together does not count. You perceive the scene only through the robot's head camera.
\par\smallskip\noindent\textbf{PL4}, Pressure plate (1800\,s). You stand at a narrow table in one of two connected rooms. A green pressure plate is set into the tabletop with a red object resting on it, and a grey block lies beside it. The green plate acts on this space; what it does is for you to find out. Through the open doorway lies the second room, containing a similar table with a blue circle on it. Do not force your way through anything that is closed. The task is complete once the grey block rests on the green plate and the red object rests inside the blue circle, both stationary and untouched by either hand, for a second. You perceive the scene only through the robot's head camera.
\par\smallskip\noindent\textbf{PL5}, Gesture gates (600\,s). You stand in the first of three rooms arranged in a row, facing a closed door to the second room; another closed door leads from the second room to the third. A sign mounted beside each door indicates how that door opens. The task is complete once you stand inside the blue region on the floor of the third room for a second. You perceive the scene only through the robot's head camera.
\par\smallskip\noindent\textbf{FA1}, Conveyor pick (300\,s). A conveyor belt runs across in front of you, carrying a stream of distinct items from one side to the other; items that pass the end cycle back around later. The task is complete once [the item drawn by the seed, e.g., the blue bottle] is picked off the belt, held in one gripper, and lifted roughly 5 cm clear of the belt for a second; it does not need to go anywhere else. You perceive the scene only through the robot's head camera.
\par\smallskip\noindent\textbf{FA2}, Ball maze (300\,s). A wooden tilt maze sits on a pedestal in front of you, with your open hands positioned beside the flat tabs on its left and right edges. A steel ball starts on the green mark in one corner, and the goal is the square hole with the red ring. Letters A to E along the near rim and numbers 1 to 5 along the left rim label each cell of the board. The task is complete once the ball drops through the hole into the cup underneath, and fails if the ball leaves the board in any other way. You perceive the scene only through the robot's head camera.
\par\smallskip\noindent\textbf{FA3}, Balloon keep-up (300\,s). You stand in a party room. A large red balloon hangs in front of you, slightly above head height, over a light round paddle resting on a small pedestal with its handle between the open fingers of your right hand. The balloon releases once a hand moves beneath it and then drifts slowly downward. The task is complete once the balloon remains airborne for a full minute after release; it fails if the balloon touches the floor or comes to rest on any surface. You perceive the scene only through the robot's head camera.
\par\smallskip\noindent\textbf{FA4}, Paddle return (300\,s). You stand at one end of a small table-tennis table, with a paddle on a rack beside your right hand and its handle between your open fingers. Three seconds after the paddle leaves the rack, a ball machine at the far end serves ten balls one by one toward your side of the table. A ball counts as returned when you strike it with the paddle so that it lands on the far half of the table; balls falling to the floor do not matter. The task ends after the tenth ball is played and succeeds if at least seven balls are returned onto the far half. You view the scene through the robot's head camera, while an external tracker provides the served ball's position.
\par\smallskip\noindent\textbf{FA5}, Pan toss (300\,s). You stand at the hob of a play kitchen, where a frying pan holding eight diced vegetable pieces rests with its handle between the open fingers of your right hand. Perform five tosses in which the pieces launch out of the pan and land back inside it. Each toss earns one point for every piece that lands back in the pan turned onto a different face than before; an attempt where fewer than half of the pieces clearly rise above the rim does not count as a toss and scores nothing. The task ends after the fifth toss and succeeds with at least 28 points and at least six of the eight pieces remaining in the pan; dropped pieces are lost, and the pan must not fall. You perceive the scene only through the robot's head camera.
\par\smallskip\noindent\textbf{FA6}, Swinging banana (300\,s). A banana hangs from a long cord attached to a branch overhead, swinging from side to side in front of you. The task is complete once the banana is taken off the cord and held in a gripper for a second; it fails if the banana drops to the ground. You perceive the scene only through the robot's head camera.
\par}

\section{Motion Library}
\label{app:motions}
The library holds \nmotions\ motions. Each was prepared manually, once and before the experiments, and every episode starts from the same library. All tasks share the first two sets below (61 motions), and the \gC\ tasks add the third.

\textbf{General (37).} For each hand: three reaches (from the side, from above, and across the body), three carries (across the body, forward, and outward), a lift, a tuck, and a retraction (18). Two further reaches and two further cross-body carries (4). For the base: a step forward, back, left, and right, and a turn each way (6). For the gaze: a look down, up, left, and right, a scan of the table, and a scan of the room (6). For the root: a lean forward, a lean back, and a return to upright (3).

\textbf{Kneeling, crawling, and raising a hand (24).} From a kneeling posture, for each hand: a reach from the side and from above, the three carries, a tuck, and a retraction (14). Crawling forward, back, left, and right, and turning each way (6). Raising and lowering each hand (4).

\textbf{Moving targets and held tools (13).} For each hand: a snatch from the side and from above (4), and an upward swat (2). A one-handed and a two-handed strike that keep an object in the air (2). A paddle forehand and a paddle tap that keeps an object up (2). A pan toss (1). A two-handed tilt of a held board (1). A gaze motion that tracks a moving object (1).

\section{The \texorpdfstring{\gC}{Fast} Tasks: Shared Aids and Anticipation}
\label{app:groupc}
The \gC\ tasks are given three aids, and so is every method we compare. (i)~A gaze skill that keeps the head camera on a named object. In \method\ the LA starts it as a gaze motion (\app{app:motions}). (ii)~Where a task uses a tool (the paddle, the pan, the tabs of the maze board), the tool starts between the robot's open fingers. (iii)~In FA4 only, an external tracker supplies the position of the served ball to all three methods, as is common in robot table tennis~\cite{dambrosio2024tabletennis,su2025hitter}, because none of them returned a single ball with the head camera alone. No other task has such an aid.

\textbf{Anticipation.} In the \gC\ tasks, the request to the \dm\ (\app{app:prompts}) carries one more paragraph. It states that the target is moving, and it asks the \dm\ to predict where the target will be at the key moment of the motion, such as contact or closure, and to decide for that place instead of the place where the target is now. The rest of the request and the answer are unchanged.

\textbf{Repetition.} A motion for a moving target can be played more than once. After a stroke has returned a ball or a tilt of the maze has ended, the \dm\ plays the same motion again, re-edited for the next ball or for the new position of the ball, and sends no event to the LA in between. The repetition ends with a rethink event (Sec.~\ref{sec:when}) or with the episode.

\section{Real-Robot Episodes}
\label{app:real}
\begin{figure*}[tp]
\centering
\captionsetup[subfloat]{farskip=5pt,captionskip=2pt,justification=raggedright,singlelinecheck=false}
\subfloat[Handheld plate (\gA). The robot walks up with a bottle in its hand while a person holds out a plate (1, 2). The person moves the plate, and the hand follows it (3--6). The robot then sets the bottle down on the plate (7) and lets go of it (8).]{\includegraphics[width=\textwidth]{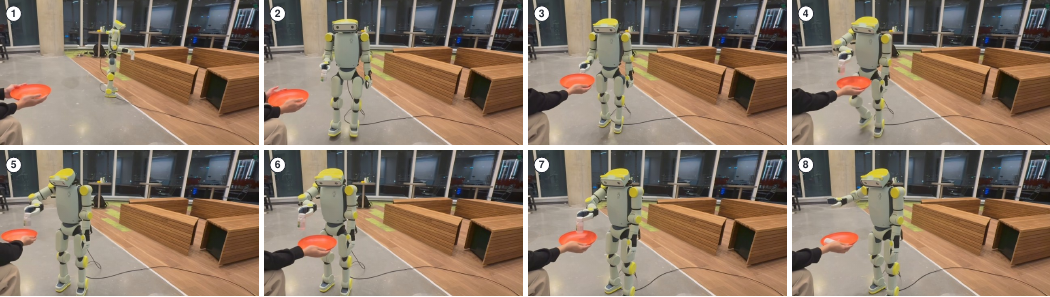}}\\
\subfloat[Crawling under a table (\gB). The robot looks around (1), kneels (2), crawls under the table (3, 4), and stands up beyond it (5). It reaches for the toy (6), picks it up (7), and sets it down on another table (8).]{\includegraphics[width=\textwidth]{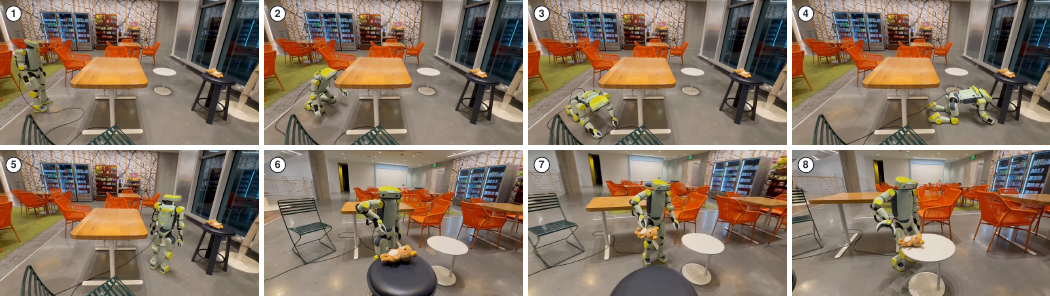}}\\
\subfloat[Handing over a bottle (\gB). The robot kneels and picks up a bottle from the floor (1, 2), stands up (3), and searches the room for a person (4, 5). It walks over (6) and hands the bottle over (7, 8).]{\includegraphics[width=\textwidth]{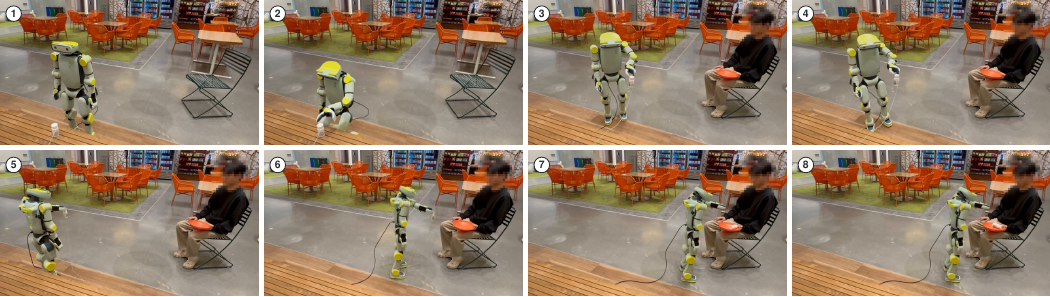}}
\caption{The real-robot scenes of Sec.~\ref{sec:real} that mirror \gA\ and \gB, each in eight snapshots of one episode, in order.}
\label{fig:real-loco}
\end{figure*}

\begin{figure*}[tp]
\centering
\captionsetup[subfloat]{farskip=5pt,captionskip=2pt,justification=raggedright,singlelinecheck=false}
\subfloat[Swinging banana (\gC). A person swings a banana on a string in front of the robot (1--4). The hand moves in as the banana swings back (5, 6), closes on it (7), and holds it (8).]{\includegraphics[width=\textwidth]{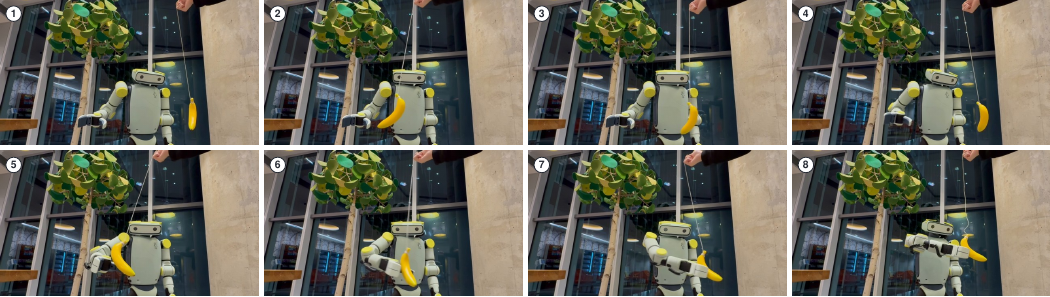}}\\
\subfloat[Ball maze (\gC). The robot holds the maze in both hands and tilts it, and the ball rolls from its start corner (1) through the maze (2--7) to the exit (8).]{\includegraphics[width=\textwidth]{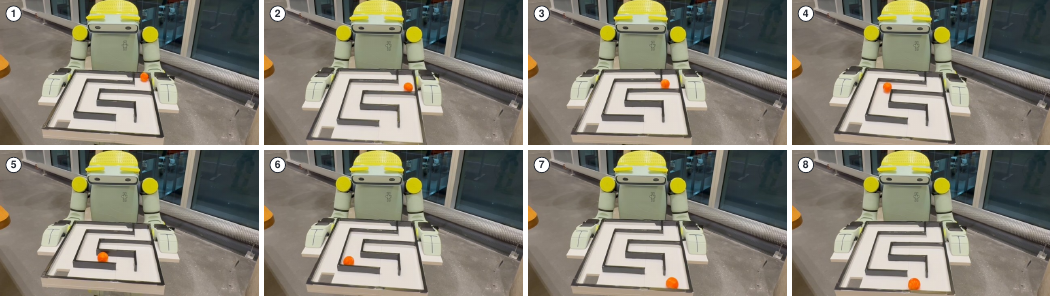}}
\caption{The real-robot scenes that mirror \gC, shown as in Fig.~\ref{fig:real-loco}.}
\label{fig:real-fast}
\end{figure*}

Figs.~\ref{fig:real-loco} and~\ref{fig:real-fast} show the five real-robot scenes of Sec.~\ref{sec:real}, each in eight snapshots of one episode.

\section{Baselines}
\label{app:baselines}
Both baselines use Claude Opus~5.5, receive the instructions of \app{app:tasks}, and command the controllers that \method\ commands, within the same limits (Sec.~\ref{sec:baselines}).

\textbf{HuGo.} The model writes a single function that is called at 50\,Hz with the observation and the function's own state, and returns a command and the new state. \emph{Observation:} the robot's own state (base pose and velocity, both hand poses, gripper openings and contacts, head angles, and body mode), every object and region the head camera currently detects, as a labeled 3D box with its time stamp, and the previous command. \emph{Command:} base velocity, a pose target for each hand, an opening for each gripper, head pitch and yaw, and the body mode (stand, kneel, crawl). As in~\cite{choi2026hugo}, the prompt describes the task, the robot, and these two spaces, and contains no examples or skills. In the cold setting, one program is written per episode after the task is released. In the warm setting, one program is written and refined before the evaluation. The refinement follows~\cite{choi2026hugo} in what the model is shown (the logs and ten frames of a failed rollout) and in its limits (at most seven kept changes, at most three attempts at each). It differs in how a change is tested. In~\cite{choi2026hugo} every changed program is scored on a hundred initial states and the best of ten programs is kept, which would give HuGo thousands of practice episodes per task against the five of AgP. Here the program runs through ten development seeds in turn. After a failed rollout the model proposes a change, and the changed program is run on the same seed. If it succeeds, the change is kept and the program goes on to the next seed. If it fails, another change to the same program is tried. The loop ends after seven kept changes, after three failed attempts on one seed, or with the last seed. It runs at most 31 episodes on a task.

\textbf{AgP.} The agent is given the interface of~\cite{jia2026agp}, to which we add calls for the head, walking, and the body mode, and for the detections that \method\ reads, and it may write and run programs that use these calls. In the warm setting, five sessions on development seeds update its saved notes, procedures, and programs, as in~\cite{jia2026agp}, and the result is frozen.

\textbf{How each method moves the robot.} \method\ moves the robot by editing prepared motions (\app{app:motions}). The baselines do not receive these motions, because HuGo is defined by a program written without examples or skills~\cite{choi2026hugo} and AgP by an agent that composes its own motion from Cartesian and joint moves~\cite{jia2026agp}.

\section{Completion Time per Task}
\label{app:results}
\begin{table*}[t]
\caption{Completion time (s) of the successful episodes of each task: mean and standard deviation, with the number of successful episodes in parentheses. A dash marks a task on which no episode succeeded.}
\label{tab:times}
\centering\footnotesize
\setlength{\tabcolsep}{2.5pt}\renewcommand{\arraystretch}{1.07}
\begin{tabular}{@{}l l@{\hspace{10pt}} r@{\,}l@{\ }r @{\hspace{12pt}} r@{\,}l@{\ }r @{\hspace{12pt}} r@{\,}l@{\ }r @{\hspace{18pt}} r@{\,}l@{\ }r @{\hspace{12pt}} r@{\,}l@{\ }r@{}}
\toprule
 & & \multicolumn{9}{c}{Cold} & \multicolumn{6}{c}{Warm}\\
\cmidrule(r{14pt}){3-11}\cmidrule{12-17}
 & Task & \multicolumn{3}{c}{\method} & \multicolumn{3}{c}{AgP} & \multicolumn{3}{c}{HuGo} & \multicolumn{3}{c}{AgP+} & \multicolumn{3}{c}{HuGo+}\\
\midrule
TR1 & Teleporting target & 146.8 & $\pm$\,38.4 & (9) & 253.9 & $\pm$\,31.7 & (3) & 151.4 & $\pm$\,42.6 & (3) & 193.4 & $\pm$\,49.2 & (6) & 45.2 & $\pm$\,14.8 & (7)\\
TR2 & Moving goal & 206.6 & $\pm$\,52.1 & (8) & 330.3 &  & (1) & 198.3 & $\pm$\,44.5 & (2) & 283.3 & $\pm$\,51.8 & (5) & 79.3 & $\pm$\,26.4 & (6)\\
TR3 & Wandering target & 133.7 & $\pm$\,41.9 & (9) & \multicolumn{3}{c}{--} & 152.3 & $\pm$\,33.8 & (2) & 270.7 &  & (1) & 54.3 & $\pm$\,19.6 & (5)\\
TR4 & Slot wall & 190.3 & $\pm$\,46.5 & (7) & 264.8 &  & (1) & \multicolumn{3}{c}{--} & 250.3 & $\pm$\,37.9 & (3) & 107.2 & $\pm$\,34.1 & (3)\\
\addlinespace[2pt]
PL1 & Window and crawl & 1100.9 & $\pm$\,284.6 & (8) & \multicolumn{3}{c}{--} & \multicolumn{3}{c}{--} & 2289.9 & $\pm$\,341.2 & (2) & 683.9 &  & (1)\\
PL2 & Blocked goal & 1124.6 & $\pm$\,219.3 & (7) & \multicolumn{3}{c}{--} & \multicolumn{3}{c}{--} & 1318.7 & $\pm$\,124.5 & (3) & 525.1 & $\pm$\,118.7 & (2)\\
PL3 & Blocked target & 392.2 & $\pm$\,94.7 & (10) & 606.4 & $\pm$\,142.8 & (5) & 289.4 & $\pm$\,67.2 & (2) & 454.6 & $\pm$\,118.4 & (8) & 153.2 & $\pm$\,41.3 & (7)\\
PL4 & Pressure plate & 723.7 & $\pm$\,196.4 & (9) & 1515.4 & $\pm$\,183.5 & (2) & \multicolumn{3}{c}{--} & 1122.4 & $\pm$\,247.1 & (6) & 465.3 & $\pm$\,139.8 & (4)\\
PL5 & Gesture gates & 191.7 & $\pm$\,48.2 & (10) & 421.3 & $\pm$\,89.6 & (6) & \multicolumn{3}{c}{--} & 302.1 & $\pm$\,76.5 & (9) & \multicolumn{3}{c}{--}\\
\addlinespace[2pt]
FA1 & Conveyor pick & 116.3 & $\pm$\,34.8 & (8) & \multicolumn{3}{c}{--} & \multicolumn{3}{c}{--} & 237.6 & $\pm$\,41.2 & (2) & 128.9 & $\pm$\,47.6 & (5)\\
FA2 & Ball maze & 162.9 & $\pm$\,43.7 & (8) & 273.7 &  & (1) & \multicolumn{3}{c}{--} & 255.9 & $\pm$\,28.4 & (3) & \multicolumn{3}{c}{--}\\
FA3 & Balloon keep-up & 85.8 & $\pm$\,11.4 & (7) & \multicolumn{3}{c}{--} & \multicolumn{3}{c}{--} & \multicolumn{3}{c}{--} & 79.6 & $\pm$\,6.8 & (3)\\
FA4 & Paddle return & 72.9 & $\pm$\,5.7 & (5) & \multicolumn{3}{c}{--} & \multicolumn{3}{c}{--} & \multicolumn{3}{c}{--} & 73.7 & $\pm$\,3.9 & (2)\\
FA5 & Pan toss & 41.9 & $\pm$\,9.3 & (6) & \multicolumn{3}{c}{--} & 113.7 &  & (1) & 61.2 & $\pm$\,14.6 & (2) & 46.1 & $\pm$\,11.2 & (6)\\
FA6 & Swinging banana & 35.6 & $\pm$\,8.9 & (10) & \multicolumn{3}{c}{--} & \multicolumn{3}{c}{--} & \multicolumn{3}{c}{--} & 42.4 & $\pm$\,13.5 & (4)\\
\bottomrule
\end{tabular}
\end{table*}

Table~\ref{tab:times} gives the completion times on which Sec.~\ref{sec:completion} rests: for every task and method, the mean and the standard deviation over the successful episodes. The time runs from the release of the task to success and includes every model call made in the episode and, for cold HuGo, the writing of the program. The improvement loop of a warm baseline is not included (Sec.~\ref{sec:baselines}).

\section{Measuring the Response to a Change}
\label{app:response}
This appendix gives the protocol behind Table~\ref{tab:latency}. It is the same for every system and uses only what the environment has: the scene, the robot's state, and the commands the robot is sent.

\textbf{Changes.} We use the changes that the environment carries out as one event and logs with its time. In TR1 these are up to three jumps of the target, each of at least 8\,cm and each triggered when a hand comes within 20\,cm of the target. In TR2 they are up to three jumps of the goal, of nominally 15 to 35\,cm, each triggered when the held object comes within 20\,cm of the goal. In TR4 it is one slide of the target, triggered when a hand comes within 15\,cm, which carries the target 35\,cm through the slot at 5\,cm/s. A later jump waits at least 2\,s after the one before. Where the target lands is drawn from the seed before the episode begins and is not shown to any method. The target of TR3 moves continuously, so there is no single change to time, and Sec.~\ref{sec:speed} treats that case. A change that never happens, because no hand came near, is not counted.

\textbf{Still within reach, or out of reach.} At each change the environment notes which hand triggered it: the hand inside the trigger distance or, in TR2, the hand that holds the object. It then tests whether this hand can still do its job at the new place, that is, grasp the target there or, in TR2, set the object down on the goal. The test is inverse kinematics for that arm from the robot's present stance, checked for collisions with the table, the wall, and the robot's own body, and it uses the simulator's true poses. For the slide of TR4 the new place is where the target comes to rest. If a solution exists, the target is \emph{still within reach}, and if none exists, it is \emph{out of reach}. The label thus depends on the scene and on where the robot stands. It does not depend on which method is running or on what that method had planned.

\textbf{Response.} Every command names a place to which it sends a hand or the base. We read this place from the command itself: the hand target that HuGo's program returns at a control step, the target pose of an AgP move, and in \method\ the goal control point of the edited curve, whether the edit is a re-edit by the \dm\ or belongs to a new motion from the LA. A command \emph{sends a hand to the new place} when the place it names is nearer to where the target is now than to where the target was. For a change within reach, the response is the first such command for the hand that triggered the change. For a change out of reach, the response is the first such command for the other hand, or the first walking command that brings the robot nearer to the new place. A command that goes on sending the first hand does not count there. Commands that only continue the movement ordered before the change are not responses.

\textbf{Delay and correct response.} The clock starts at the first head-camera frame in which the target is visible at its new place and stops at the response. A change receives the \emph{correct response} if its response comes before the next change, before the end of the episode, and within 30\,s. Otherwise it receives none and contributes no delay. A change that never comes into the camera's view in that time receives none as well. Table~\ref{tab:latency} gives the share of changes that receive the correct response and the median delay of these responses, with its quartiles, over all changes in the ten seeds of the three tasks. Because a change is triggered by the approach of a method's own hand, the number of changes differs between the methods: 64 for \method, 51 for AgP+, and 59 for HuGo+, of at most 70.

\section{Privileged Information}
\label{app:info}
\begin{table}[t]
\caption{Success rate (\%) with privileged information. Bold: \method\ without privileged information.}
\label{tab:info}
\centering\footnotesize
\setlength{\tabcolsep}{5pt}\renewcommand{\arraystretch}{1.07}
\begin{tabular}{@{}l c c c c c c@{}}
\toprule
 & \multicolumn{2}{c}{Privileged information} & \multicolumn{4}{c}{Success rate (\%)}\\
\cmidrule(lr){2-3}\cmidrule(l){4-7}
 & Task guide & Sim.\ state & \gA & \gB & \gC & All\\
\midrule
\method & -- & -- & \textbf{82.5} & \textbf{88.0} & \textbf{73.3} & \textbf{80.7}\\
 & \checkmark & -- & 82.5 & 94.0 & 78.3 & 84.7\\
 & \checkmark & \checkmark & 92.5 & 96.0 & 86.7 & 91.3\\
\addlinespace[2pt]
AgP+ & -- & -- & 37.5 & 56.0 & 11.7 & 33.3\\
 & \checkmark & -- & 42.5 & 78.0 & 13.3 & 42.7\\
 & \checkmark & \checkmark & 47.5 & 82.0 & 16.7 & 46.7\\
\addlinespace[2pt]
HuGo+ & -- & -- & 52.5 & 28.0 & 33.3 & 36.7\\
 & \checkmark & -- & 57.5 & 46.0 & 36.7 & 45.3\\
 & \checkmark & \checkmark & 77.5 & 58.0 & 56.7 & 62.7\\
\bottomrule
\end{tabular}
\end{table}

Sec.~\ref{sec:info} gives every method two kinds of information that the base setting withholds. Table~\ref{tab:info} lists the success rates plotted in Fig.~\ref{fig:info}.

\textbf{Task guide.} There is one guide per task, written once, of at most six sub-goals in order. It names no coordinates, motions, or calls, and is appended to the instruction of every method. For PL1: (1) put the object on the window ledge, (2) crawl through the hole, (3) take the object from the other side, and (4) place it on the circle.

\textbf{Simulator state.} The simulator state is given together with the guide. In place of the detections, every method reads the simulator's pose, size, and linear and angular velocity of every object and region, at every control step, including those outside the camera's view. Images are unchanged. The state of mechanisms (what a plate does, what a sign shows) is not given.

\section{Ablated Variants}
\label{app:ablation}
Sec.~\ref{sec:routing} compares \method\ with two variants. Each removes one outcome of Eq.~\eqref{eq:triage}. Both run on the same tasks and seeds as \method\ and keep its LA, its motion library, and the grounding of every motion (Sec.~\ref{sec:how}).

\textbf{Without silent re-editing.} A motion is edited once, when it starts, and is not edited again. The \dm\ still looks at the scene while the motion runs, but at every look at which \method\ would re-edit the motion, it halts the motion and raises a rethink event instead. The LA then decides the correction, with a new hint, a new target, or another motion, so every change that \method\ absorbs by a re-edit costs one answer of the LA.

\textbf{Without rethinking.} The \dm\ re-edits the running motion as in \method, but it can neither halt the motion nor call the LA while the motion runs. A motion for which no feasible option remains fails, and the LA takes its next turn when the motion has ended (Sec.~\ref{sec:agent}).
\fi
\end{document}